\documentclass{article}

\usepackage{graphicx}
\usepackage{amsmath}
\usepackage{subcaption}
\PassOptionsToPackage{numbers}{natbib}
 \usepackage[dblblindworkshop, final]{neurips_2026}
\workshoptitle{PTA: From Pretrained Representations to Acting Agents}
\usepackage[utf8]{inputenc} % allow utf-8 input
\usepackage[T1]{fontenc}    % use 8-bit T1 fonts
\usepackage{hyperref}       % hyperlinks
\usepackage{url}            % simple URL typesetting
\usepackage{booktabs}       % professional-quality tables
\usepackage{amsfonts}       % blackboard math symbols
\usepackage{nicefrac}       % compact symbols for 1/2, etc.
\usepackage{microtype}      % microtypography
\usepackage{xcolor}         % colors

\title{Rethinking Tabular Foundation Models for Decision Making with Enterprise Data: Ontology Renormalization for Transferable Representations}

\author{%
  Joongyeub Yeo \\
  Lirio, Inc.\\
  \texttt{jyeo@lirio.com} \\
  \And
  Christopher T. Symons \\
  Lirio, Inc.\\
  \texttt{csymons@lirio.com} \\
}

\begin{document}

\maketitle

\begin{abstract}
The next frontier for enterprise AI will include the development of flexible, pervasive systems that can take enterprise-level objectives and automate decision-making in a manner that optimizes for them. Building such systems at scale requires foundation models specifically designed for enterprise data, yet private enterprise tables are generally not accessible as training data for general-purpose foundation models. Moreover, enterprise tables are fragmented across clients, campaigns, and operational units, with heterogeneous and often non-overlapping schemas. We address this challenge through $\textit{ontology renormalization}$; rather than forcing heterogeneous schemas into a shared feature vocabulary, we map each row into a fixed set of $G$ persistent, objective-aligned groups. We pretrain a tabular backbone with self-supervised grouped tabular JEPA (GT-JEPA). We study this framework in healthcare engagement, where new programs frequently face severe cold-start and sparse feedback. On proprietary program tables, leave-one-program-out evaluation with a frozen backbone and label-only holdout shows that GT-JEPA improves engagement-propensity ranking relative to the same grouped encoder without SSL. This suggests that the learned representation can transfer across programs, even when their data schemas differ and they come from several clients, and that downstream decision-making can be effectively supported from the shared backbone.
\end{abstract}
\section{Introduction}
A key challenge in building autonomously learning agentic
workflows for novel tasks is constructing a relevant conceptual model of the
state and action spaces on which to learn.
As new AI applications increasingly require real-world interaction for learning~\citep{silver2025experience},
this challenge will only become more pervasive and central to future
advances.
Shared-structure learning is one of the more important principles underlying
modern machine learning successes~\citep{obandoceron2026,yang2021representation}, but effective
learning with limited interactions still requires some model
specialization.
Therefore, there is a need for modeling approaches that can capture higher-level
latent representations that set up individual decision models for success, while
ensuring that those representations are specialized enough to facilitate learning
in budget-limited interaction environments and flexible enough to deal with
real-world data challenges. We study this need in the setting of enterprise engagement decision systems.
\paragraph{Engagement systems}
Engagement systems decide whether to send a communication and, if so, what, when, and
how. These settings are often cast as contextual bandits and treatment policies in mobile health and
clinical care~\citep{tewari2017mhealth,gottesman2019rlhealth}.
Each decision depends on user state, so a reliable state representation is a prerequisite
for reusable decision-making~\citep{sutton2018rl}, including frozen pretrained encoders for
downstream control~\citep{nair2022r3m,ma2023vip,yang2021representation}.
This need is acute in enterprise settings, where pipelines are built per client, program,
and use case, and a shared backbone must support many interdependent decision heads on
fragmented tables.
However, building such a shared backbone is hard for several reasons.
% \subsection{Cold start and sparse feedback}
% A new program or campaign may need to personalize its decisions from day one without existing labels. 
% Several factors make learning directly from the new program difficult:
% \begin{itemize}
% \item Limited experimentation: A/B tests may require more time than the campaign horizon allows.
% \item Limited offline evaluation: Positivity and logged propensities are often unavailable when historical policies are deterministic.
% \item Sparse feedback: Patients may generate only zero or a few feedback events, limiting the effectiveness of interaction-based learning.
% \item Non-stationary response: Patient responsiveness can change over the course of a communication history.
% \item Path-dependent sparsity: Jointly modeling decisions creates increasingly sparse training cells, such as $\mathrm{program}\times\mathrm{channel}\times\mathrm{send\ time}\times\mathrm{content}\times\mathrm{outcome}$. These sparse and biased interactions are difficult to learn and reuse, increasing overfitting and limiting transferable structure for new programs.
% \end{itemize}
\paragraph{Cold start and sparse feedback}
A new program or campaign may need to personalize decisions from day one without existing labels, making direct learning difficult due to limited experimentation within the campaign horizon, limited offline evaluation when positivity and logged propensities are unavailable, sparse patient feedback, and non-stationary responsiveness over communication histories. Moreover, jointly modeling multiple decision dimensions introduces path-dependent sparsity, with training cells such as $\mathrm{program}\times\mathrm{channel}\times\mathrm{send\ time}\times\mathrm{content}\times\mathrm{outcome}$ becoming increasingly sparse and biased. These limitations make the resulting models difficult to learn and reuse, increasing overfitting and leaving limited transferable structure for new programs.

\paragraph{Heterogeneous enterprise schemas}
Enterprise tables are heterogeneous and siloed across clients.
Different clients have data with different fields, and even similarly named fields may
carry different contextual meaning or insights.
Moreover, fields that contain useful information for one client might be absent for
another. This creates a fundamental tension for conventional tabular representation
learning~\citep{ke2017lightgbm,chen2016xgboost,grinsztajn2022whygbdt,arik2021tabnet,huang2020tabtransformer,gorishniy2021revisiting,somepalli2022saint,yoon2020vime,bahri2022scarf,ucar2021subtab,thimonier2025tjepa,wang2022transtab,zhu2023xtab,yang2024unitabe,kim2024carte,kim2025tarte}
or tabular foundation
models~\citep{hollmann2023tabpfn,hollmann2025tabpfnv2,qu2025tabicl,tran2024tabularfm,vanbreugel2024tfmpriority,cong2025tfmposition,fey2025kumorfm,kong2026tabfm},
which either assume identical schemas or pretrain over a
union of columns. The problem is particularly acute for private enterprise data. These tables are generally not accessible to general-purpose tabular foundation models during pretraining. 
Meanwhile, enterprise tables often share higher-level objectives and decision
spaces to some extent---for example, identifying patients who are more likely to engage in healthcare communications, regardless of specific campaigns or programs.

\paragraph{Thesis: shared latent coordinates, not shared columns}
We argue that the key to transfer across enterprise programs is not a shared
column vocabulary, but a shared latent coordinate system. If clients measure a similar underlying state differently, then their raw columns need not be identical for their representations to be comparable. 

What can be shared is a set of persistent abstractions that domain experts can identify as
relevant to the underlying objective, instead of being freely discovered from data.
In healthcare and medical setting, these may include demographics, clinical history,
socioeconomic context, and engagement history. These abstractions define the shared coordinates, while self-supervised learning determines how raw-column information is encoded within them.

We introduce ontology renormalization, which coarse-grains each heterogeneous row into $G$ persistent ontology groups:
\[
W \in \mathbb{R}^{G\times d}
\]
where $G$ is the number of ontology groups and $d$ is the embedding dimension within each group. This constrains representation learning to curated, objective-aligned abstractions rather than an unconstrained feature space, while producing a representation independent of any particular downstream decision. We implement this design with grouped tabular JEPA (GT-JEPA), and evaluate whether the frozen backbone supports label-holdout transfer across enterprise programs.

In this view, the goal is not a larger model for every task, but an appropriate state abstraction for each enterprise and its objectives: the ontology defines the shared coordinates, and self-supervised pretraining learns their representation geometry. This context-specific representation, rather than a universal feature vocabulary, enables transfer across programs and downstream decisions within the enterprise.

\section{Method: ontology renormalization and GT-JEPA}
The proposed framework has three ingredients: (i) map heterogeneous rows into a fixed
ontology layout; (ii) pretrain a backbone with self-supervised GT-JEPA; (iii) freeze the backbone and train only a light downstream task probe.
SSL objectives are adapted from T-JEPA~\citep{thimonier2025tjepa}, following the
joint-embedding predictive family~\citep{assran2023ijepa}.
The architectural difference from the original T-JEPA paper is the prediction space: we
predict group latents in a curated $G{\times}d$ layout, not per-column embeddings in a
union vocabulary.
\begin{figure}[t]
\centering
\includegraphics[width=0.95\linewidth]{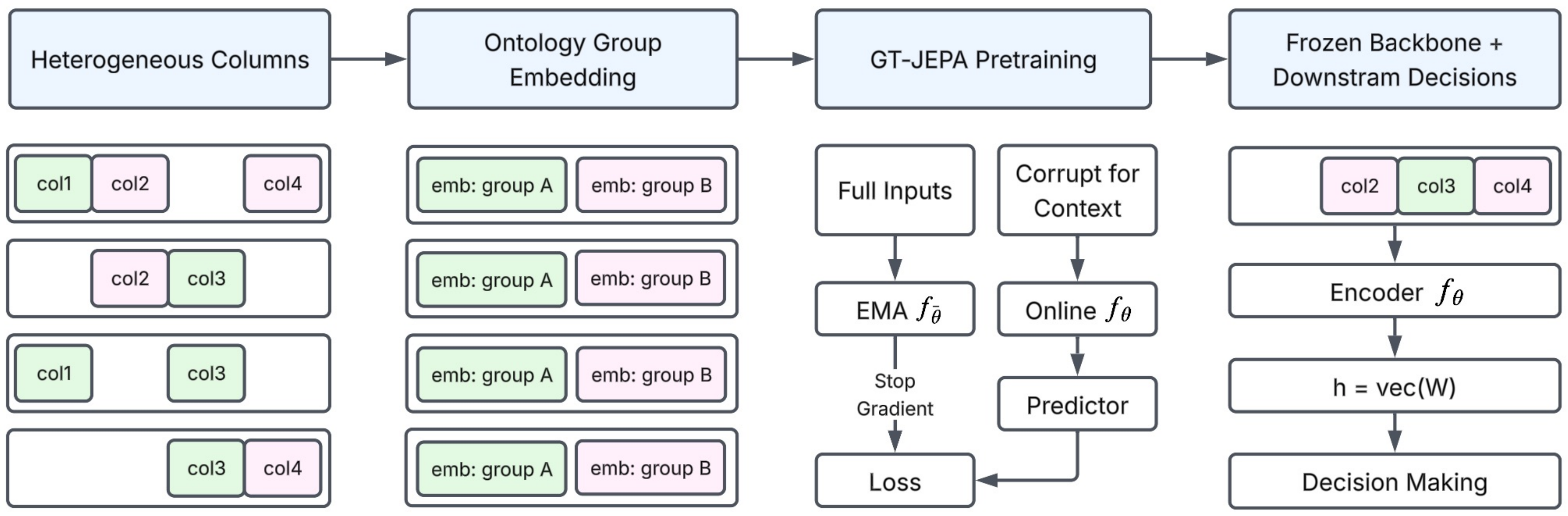}
\caption{\textbf{Ontology-aligned GT-JEPA pipeline.}
Heterogeneous columns (colors = ontology membership) are pooled into shared group
embeddings, \(W\). GT-JEPA pretrains by predicting EMA target group latents from a
corrupted context. The encoder is then frozen;
\(h=\mathrm{vec}(W)\) feeds downstream decision heads.}
\label{fig:pipeline}
\end{figure}
\paragraph{Ontology renormalization}
Each program's columns are routed into $G$ persistent, objective-aligned groups. 
Within each group, $g$, column-level representations are aggregated (by masked attention) into a group latent
$\mathbf{z}_g\in\mathbb{R}^{d}$.
Then, stacking groups yields the patient state
\begin{equation}
W=f_\theta(x)=\bigl[\mathbf{z}_1;\ldots;\mathbf{z}_G\bigr]
\in\mathbb{R}^{G\times d},
\qquad
h=\mathrm{vec}(W)\in\mathbb{R}^{Gd}.
\label{eq:backbone}
\end{equation}
Note that the inductive bias is shared \emph{coordinates}, not shared \emph{columns}.
Thus, curation scales with the ontology $O(G)$, not with the size of the union feature
vocabulary, and every downstream decision agent sees the same interface regardless of which
client columns were present.
In materializing each column, we distinguish structurally absent columns from observed
values so that missingness is not confounded.

\paragraph{Pretraining}
We follow the core idea of T-JEPA pretraining~\citep{thimonier2025tjepa}, but at the group level instead of the
column level.
On pooled multi-program rows and without engagement labels, we corrupt a context view
$\tilde X$ by group-block masking: whole ontology groups are dropped with fixed
probability (at least one active group when the row is non-empty).
On a dropped group, we zero the values and category ids but leave masks unchanged, so the
online encoder can see that the factor exists in the schema without seeing its contents.

The \emph{online} encoder $f_\theta$ is the network being trained and sees only the corrupted row. The \emph{target} encoder $f_{\bar\theta}$ is a slow copy of those weights (exponential moving average): $\bar\theta\leftarrow\tau\bar\theta+(1-\tau)\theta$ with $\tau$ close to $1$ under stop-gradient\footnote{\emph{Stop-gradient} means we do not train through the target; it moves only via EMA (exponential moving average). Note that the loss matches \emph{representations}, not raw table cells~\citep{assran2023ijepa,thimonier2025tjepa}.}. The predictor $g_\phi$ matches online-target group latents. The intention is that the model must recover whole objective-aligned factors from
complementary groups. 
The main loss is an activity-weighted latent MSE over groups that contain any observed fields:
\begin{equation}
\mathcal{L}_{\mathrm{GT\text{-}JEPA}} = \frac{\sum_{b,g}a_{bg}\,\bigl\|
\hat W_{bg}-\mathrm{sg}(W^{\mathrm{tgt}}_{bg})
\bigr\|_2^2}
{d\sum_{b,g}a_{bg}+\varepsilon},
\end{equation}
where $\mathrm{sg}$ denotes stop-gradient, and $a_{bg}$ indicates whether group $g$ contributes to the loss for row $b$.  
\paragraph{Frozen probe with label holdout}
After pretraining, we freeze the encoder $f_\theta$ and train only a shallow
engagement-propensity head on flattened $h$.
The head is fit on \emph{source} programs only and evaluation is performed via leave-one-program-out on a
held-out \emph{target} program, whose labels are never used to update the probe. Freezing is intended for robustness of the latent representation under this label-only holdout protocol.
If the backbone were fine-tuned end-to-end on source labels, then it could re-absorb any
source idiosyncrasies and missingness shortcuts that do not transfer.

\section{Experiments}
\begin{figure}[t]
\centering
\begin{subfigure}[t]{0.48\linewidth}
  \centering
  \includegraphics[width=\linewidth]{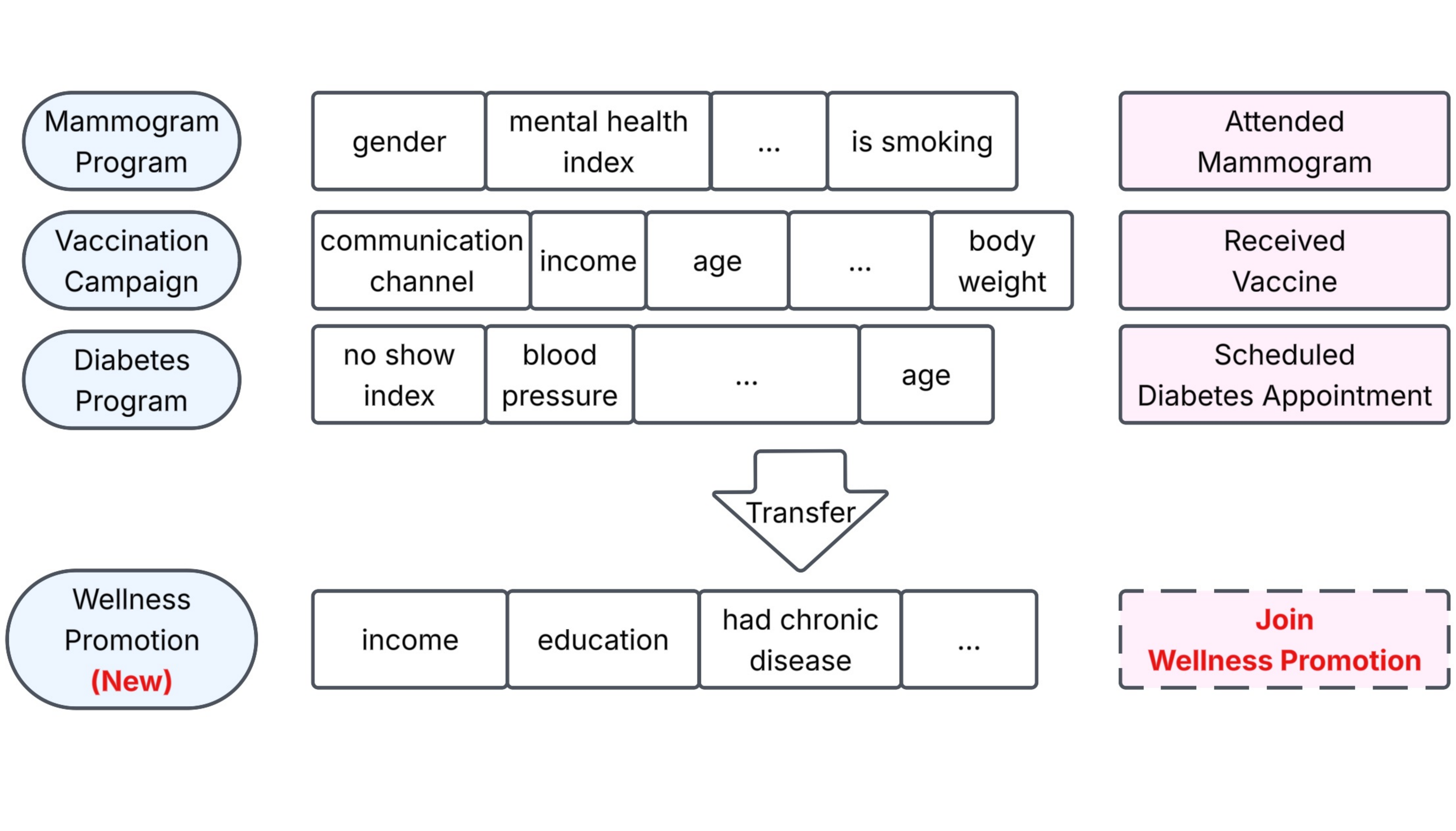}
  \caption{Transfer-test protocol (schematic)}
  \label{fig:lopo-protocol}
\end{subfigure}\hfill
\begin{subfigure}[t]{0.48\linewidth}
  \centering
  \includegraphics[width=\linewidth]{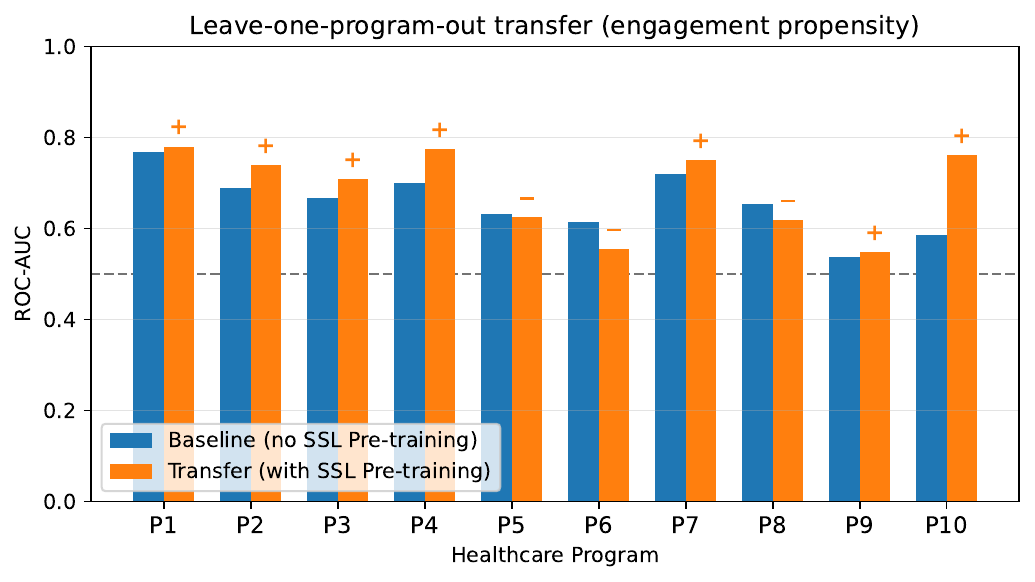}
  \caption{Leave-one-program-out results}
  \label{fig:lopo-results}
\end{subfigure}
\caption{\textbf{Leave-one-program-out transfer test.}
\textbf{(a)}~Source programs (e.g., mammogram, vaccination, diabetes) have heterogeneous schemas and observed labels; the held-out
target (wellness) has a different column set, and its label is unused in probe training. Pooled SSL may include unlabeled target features.
\textbf{(b)}~Same grouped pooling throughout: baseline = no SSL; transfer = GT-JEPA
SSL (not a T-JEPA vs.\ GT-JEPA comparison).
Actual program names are withheld (P1--P10) for proprietary-data and compliance reasons.}
\label{fig:lopo}
\end{figure}

For each of ten held-out programs, we compare a baseline trained without pretraining
against transfer with pretraining. Both arms use the \emph{same} ontology-grouped layout; the baseline is a randomly
initialized grouped encoder with no pretraining (probe trained on source labels only), and the transfer arm adds GT-JEPA pretraining before freezing.
We do not report a non-grouped T-JEPA arm here; under program-pooled
heterogeneous schemas, a shared column vocabulary makes structurally absent fields a
strong program fingerprint, so SSL can learn ``which program is this?'' rather than
behavior that transfers to a program whose labels were held out.
The comparison therefore attributes gains to SSL under a \emph{fixed} ontology layout, not
to ontology renormalization versus a union-of-columns or random-group control. As shown in Figure~\ref{fig:lopo}, the pretrained representation improves mean ROC-AUC from $0.657$ to $0.686$, winning on $7/10$ programs. Note that both bars stay above chance on every program, since even the baseline may contain some intersecting common columns (e.g., age and health insurance information) that can convey non-trivial signals. The heterogeneous gains may reflect differences in program data size and the limited extent of hyperparameter search. Nevertheless, it provides evidence that the representation captures useful signal under label holdout.

The main intention is not better engagement classification per se. Rather, engagement-propensity ranking is a probe of whether a specialized frozen $h$ provides reusable structure for downstream decision-making~\citep{yang2021representation}. Ranking performance suggests that $h$ captures useful features that a task-specific model can use to distinguish more or less likely contributions of its actions to the observed feedback, without re-learning the sparse table from scratch. We do not measure this attribution here, and other possible heads (what, when, or channel) remain a hypothesis. Although the experiment does not constitute an online agent or reinforcement-learning evaluation~\citep{gottesman2019rlhealth}, it does show a prerequisite for such systems: a transferable representation of state on which decision models can build---specialization with flexibility, and a concrete step from pretrained tabular representations toward acting systems.
\section{Limitations and future work}
This study provides initial evidence for our thesis, but several limitations remain and motivate future work.
We do not report the curated ontology to a union of columns or to random groups, so the experiment cannot attribute gains to grouping. The method depends on a human-curated map, and misspecified ontologies may lead to incorrect feature routing. The backbone is trained on sampled tables, so larger-scale pretraining with better sampling and weighting may help. While the training curves show no apparent representation collapse~\citep{thimonier2025tjepa}, a more systematic study of collapse in GT-JEPA remains open. Auxiliary information such as program metadata or additional data sources could further enrich the representation learning.
A longer-term extension is an application to conversational agents that require sequential decision-making (what to say, when to intervene, and whether to continue); real-time signals would be written to backend tabular data, the frozen backbone updates $h$, and the updated representation would be fed back to the agent to condition its next action, without retraining a program-specific encoder.

\bibliographystyle{plainnat}
\bibliography{references}
\end{document}